\documentclass[letterpaper, 10 pt, conference]{ieeeconf}  

\usepackage{graphicx}
\usepackage{amsmath,amsfonts}
\usepackage{booktabs}
\usepackage{graphicx}
\usepackage{tabularx}
\usepackage{array}
\usepackage{multirow}
\usepackage{graphicx}
\usepackage{subcaption}
\usepackage{comment}
\usepackage{float}

\usepackage{cite}

\makeatletter
\let\NAT@parse\undefined
\makeatother

\usepackage{hyperref}
\usepackage{orcidlink}

\hypersetup{
    colorlinks=true,
    linkcolor=blue,
    citecolor=blue,
    urlcolor=blue
}


\IEEEoverridecommandlockouts                              

\title{\LARGE \bf
Generalization Across Reference Sequences in Transformer-Based Quadrotor Motor Control
}

\author{Zakaria Lemhaouri$^{1}$\,\orcidlink{0009-0008-0235-8897}
\\[0.5em]
{\small\textit{Preprint --- December 2026}}
\thanks{$^{1}$ Z. Lemhaouri is with laboratoire Integr’It, Esiee-It, France.
{\tt\small zlemhaouri@esiee-it.fr}}
}

\begin{document}

\maketitle
\thispagestyle{empty}
\pagestyle{empty}

\begin{abstract}
Vision-language-action (VLA) models are gaining increasing attention in aerial robotics. In existing approaches, these models can interpret visual observations and natural language instructions to generate reference waypoints, while a separate autopilot handles stabilization and trajectory tracking. In this letter, we investigate the capability of a lightweight Transformer, a fundamental building block of VLA models, to perform low-level quadrotor control as a first step toward a unified navigation and flight control architecture. Through imitation learning, the Transformer learns from a Koopman-based model predictive controller (KQ-LMPC) to directly generate individual motor thrust commands. Closed-loop simulations demonstrate that the proposed controller achieves centimeter-level tracking accuracy on previously unseen trajectories while producing smoother motor commands than the expert. Furthermore, the Transformer exhibits superior generalization capabilities compared with a similarly sized multilayer perceptron when the number and temporal distribution of reference waypoints differ from those encountered during training. Finally, a controlled ablation study highlights the contribution of learned cross-attention to trajectory tracking accuracy.

\end{abstract}

\smallskip
{\small\noindent
\par}

\section{INTRODUCTION}
Transformer-based architectures are paving the way for more intuitive human–robot interaction through high-level instructions expressed in natural language \cite{brohan2023can,chen2025typefly}. Given their demonstrated capabilities in semantic reasoning, decision-making, and task planning \cite{brohan2023can,zitkovich2023rt}, a natural question arises regarding how far their role can extend along the control chain of unmanned aerial vehicles (UAVs). Can Transformer-based architectures reach the level of individual motor thrust commands while maintaining the accuracy and robustness required for continuous closed-loop flight control? Their contribution could thus extend beyond translating high-level instructions into sequences of actions subsequently executed by separate planning and control modules \cite{chen2025typefly}. This perspective is particularly relevant to autonomous flight, where the sequential execution of perception, mapping, and planning modules can introduce additional computational latency and lead to the accumulation of errors, potentially degrading navigation performance during high-speed maneuvers or in the presence of sensor noise \cite{loquercio2021learning}.

Transformers are fundamentally neural architectures, and neural controllers are far from new in robotics \cite{lewis1995neural}. Despite decades of research in neural control, conventional control techniques remain widely adopted, particularly in UAV applications \cite{lopez2023pid}, owing in part to their well-established analytical foundations and the possibility of formally assessing closed-loop stability and tracking performance under specified assumptions \cite{andrien2024model}. Much as the attention mechanism has transformed the processing of sequential information, particularly in natural language processing \cite{vaswani2017attention}, it is reasonable to investigate whether it can bring similar advances to neural control in robotics. In the context of trajectory tracking, can attention enable a neural controller to selectively exploit future reference information according to its relevance to the current control action?

Through behavior cloning, neural networks can learn quadrotor control policies by imitating conventional expert controllers \cite{zhang2016learning,tagliabue2022efficient}. In this letter, we investigate this capability at the level of individual motor thrust commands and how accurately and robustly a learned controller can generalize to unseen conditions? Can it even outperform its own expert in specific aspects of control, such as tracking accuracy, control smoothness, or terminal hover precision?

Generalization to previously unseen trajectories is arguably a fundamental requirement for any learned trajectory-tracking controller. A less obvious, yet equally relevant, question is whether the controller can maintain its performance when the same maneuver is described through a different number or temporal distribution of reference waypoints.

This investigation is motivated by the broader perspective of a unified Transformer-based architecture spanning high-level instruction processing and low-level control. Just as linguistic instructions of different lengths can convey the same intent, a limited number of appropriately distributed reference waypoints may suffice to describe a desired maneuver \cite{mellinger2011minimum,tankasala2023accelerating}.

Finally, given the central role of attention in Transformer architectures, we investigate whether learned cross-attention contributes to the robustness of these generalization capabilities and helps narrow the performance gap between neural and conventional controllers.

The contribution of this work can be summarized as a direct motor-level imitation learning, generalization across reference representations, and experimental isolation of the contribution of learned cross-attention.

The remainder of this letter is organized as follows. Section II reviews the related work. Section III presents the proposed methodology, and Section IV describes the experimental protocol. Section V presents the experimental results, which are subsequently discussed in Section VI. Section VII concludes the letter.

\section{Related work}
In UAVs, Transformers have been used for visual perception, task planning, and navigation~\cite{kheddar2026recent}. For instance, AVTrack uses a Vision Transformer for real-time target tracking as the viewpoint changes~\cite{wu2025learning}. At the mission level, TypeFly uses a large language model to translate natural language instructions and scene descriptions into programs that invoke predefined drone skills~\cite{chen2025typefly}. End-to-end approaches differ in how far they extend along the flight control chain. AirVLA adapts a vision--language--action model pretrained for robotic manipulation to aerial pick-and-place tasks and sends position and yaw setpoints to PX4 autopilot ~\cite{tucker2026pi}. For obstacle avoidance, Bhattacharya et al.~\cite{bhattacharya2025vision} combine a Vision Transformer with recurrent layers to map depth images to velocity commands. GRaD-Nav++ predicts body rates and collective thrust from visual observations, language instructions, and vehicle state information~\cite{chen2026grad}. In each case, a separate controller computes the individual motor commands.

In the context of learned quadrotor control, Zhang et al.~\cite{zhang2016learning} used model predictive control (MPC) to train a policy that directly commanded rotor speeds in simulation. RAPTOR extends direct motor control across quadrotors with different dynamics by distilling multiple reinforcement learning policies into a single recurrent policy~\cite{eschmann2026raptor}. Tagliabue et al.~\cite{tagliabue2022efficient} evaluated how well a policy trained to imitate robust tube MPC handles unseen disturbances. The influence of reference information on control performance and generalization has also been investigated in several studies. Kunapuli et al.~\cite{kunapuli2025leveling} identified unequal access to future references as a source of bias in comparisons between learned and conventional controllers. In trajectory generation, Tankasala and Pryor~\cite{tankasala2023accelerating} tested a Transformer on waypoint sequences longer than those used for training. TransMPC addresses a related problem in predictive control by generating control sequences for variable prediction horizons~\cite{wu2026transformer}. For quadrotor attitude tracking, HPA-PPO uses attention over past observations and future references to correct the output of a PID controller~\cite{li2027hpa}. For position tracking, Huang et al.~\cite{huang2023datt} trained DATT to command body rates and collective thrust using a reward that accounts for position error, yaw, and velocity. They also examined how tracking accuracy varies with the number of evenly spaced reference positions.\\

We investigate whether a transformer-based controller that directly predicts individual rotor thrusts can retain tracking accuracy when both the number and timing of reference waypoints change within a fixed preview horizon.

\section{Method}

\subsection{Transformer-Based Quadrotor Control Architecture}
\begin{figure}[!htbp]
    \centering
    \includegraphics[width=0.7\columnwidth]{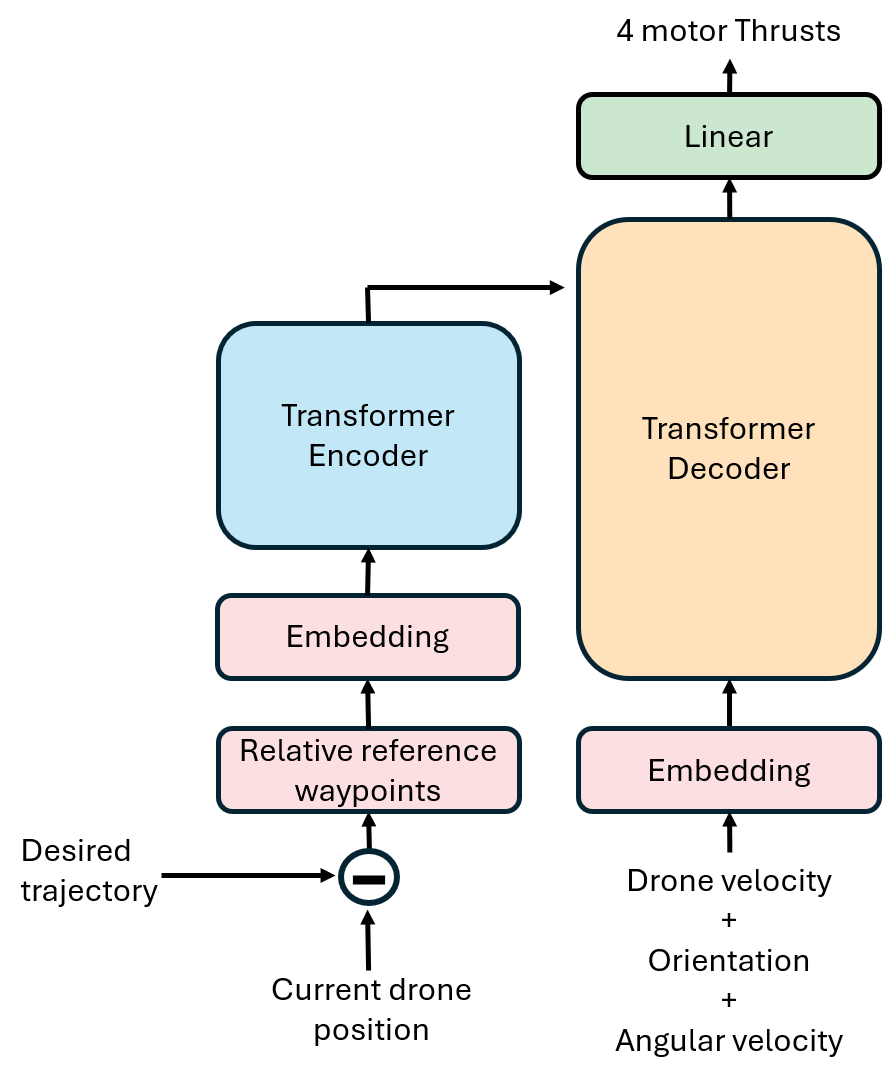}
    \caption{Architecture of the proposed Transformer controller. The encoder processes reference waypoints expressed relative to the current UAV position. The decoder uses the embedded UAV state to attend to the encoded waypoints through cross-attention. A linear layer predicts the four individual rotor thrust commands.}
    \label{fig:arch}
\end{figure}

The Transformer architecture used for quadrotor control is illustrated in Fig.\ref{fig:arch}.

At each control timestep, a reference waypoint consists of the desired three-dimensional position and yaw angle $(x_d,y_d,z_d,\psi_d)$. The quadrotor receives a sequence of \(K\) reference waypoints distributed over a fixed prediction horizon of 1 s. The number of reference waypoints and their temporal distribution are subsequently varied in the generalization experiments.

Each reference waypoint is expressed relative to the current position of the quadrotor. The desired yaw angle is represented by its sine and cosine to avoid angular discontinuities. Accordingly, each reference token is defined as:
\[
\mathbf{r}_{t,i} =
\begin{bmatrix}
\mathbf{p}_{d}(t+\tau_i)-\mathbf{p}(t)\\
\sin(\psi_d(t+\tau_i))\\
\cos(\psi_d(t+\tau_i))
\end{bmatrix}
\in\mathbb{R}^{5},
\]

where \(\tau_i\) denotes the temporal offset of the \(i\)-th reference waypoint.

The reference tokens are projected into a 32-dimensional embedding space and combined with learned temporal embeddings before being supplied to the Transformer encoder. Each temporal embedding is indexed by the corresponding waypoint’s time offset on a fixed 0.1 s grid. Since all 11 temporal offsets are encountered during training at \(K=11\), temporal generalization refers here to previously unseen combinations of these offsets. The encoder consists of a multi-head self-attention mechanism and a position-wise feedforward network, each accompanied by residual connections and layer normalization.

The decoder receives the current quadrotor state, excluding its absolute position, which is already incorporated into the relative reference representation. The resulting 15-dimensional state vector consists of the linear velocity, rotation matrix and angular velocity of the quadrotor: 
\[
\mathbf{s}_t =
\begin{bmatrix}
\mathbf{v}_t\\
\mathrm{vec}(\mathbf{R}_t)\\
\boldsymbol{\omega}_t
\end{bmatrix}
\in\mathbb{R}^{15}.
\]
The state vector is linearly projected into the same embedding space and processed by the decoder's self-attention module. The resulting representation serves as the query for the subsequent cross-attention module, while the encoder outputs provide the keys and values. This mechanism allows the controller to adaptively weight the reference waypoints according to the current quadrotor state.

Finally, the decoder output is supplied to a linear layer that predicts the four individual motor thrusts after denormalization,
\[
\mathbf{u}_t =
\begin{bmatrix}
T_1 & T_2 & T_3 & T_4
\end{bmatrix}^{\top}.
\]
The proposed architecture comprises a single encoder layer and a single decoder layer, with four attention heads and a feedforward hidden dimension of 64, resulting in a total of 22,692 trainable parameters.

For comparison, a multilayer perceptron (MLP) with a comparable number of trainable parameters (22,686) is implemented as a baseline controller. Both architectures receive the same state and reference information. The MLP accommodates variable-length references through a fixed-size input representation with a binary mask indicating the available waypoints.
\subsection{Simulation Environment and Dataset Generation}
\begin{figure}[!htbp]
    \centering
    \includegraphics[width=0.8\columnwidth]{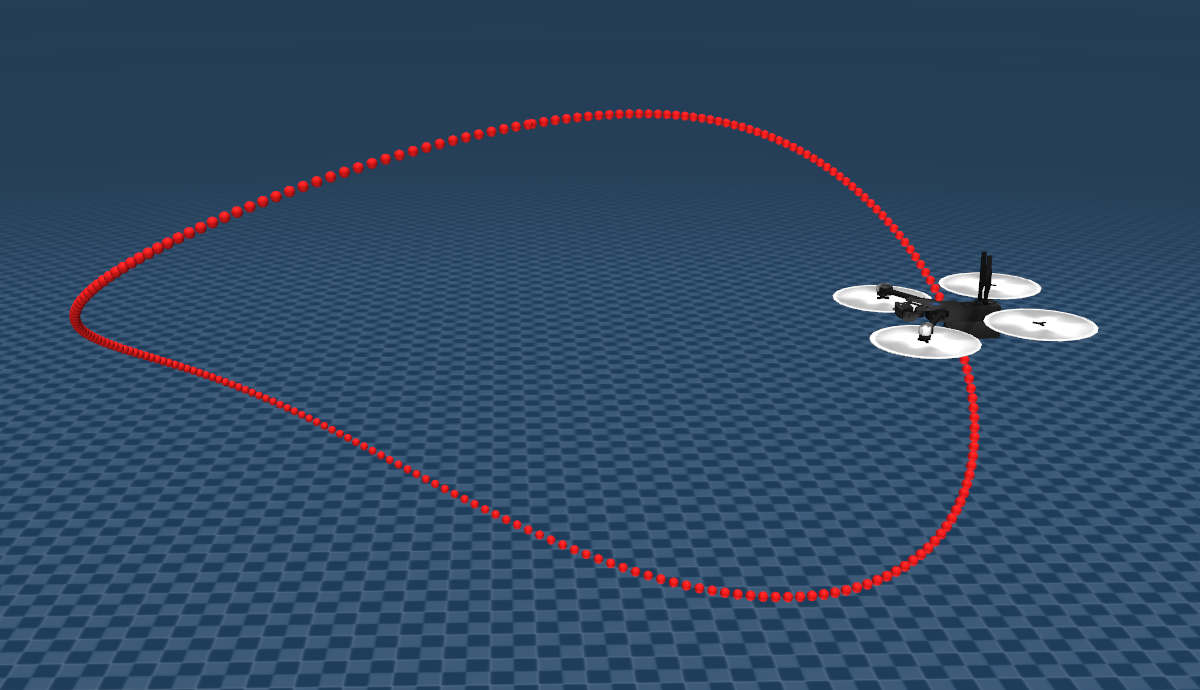}
    \caption{Skydio X2 quadrotor in the MuJoCo simulation environment. The red dots represent the waypoints of an illustrative reference trajectory.}
    \label{fig:sim}
\end{figure}

The proposed controller is implemented and evaluated using a simulated Skydio X2 quadrotor in the MuJoCo physics engine, as illustrated in Fig. \ref{fig:sim}.

The quadrotor has a mass of 1.325 kg and operates at a control frequency of 50 Hz, while the physics simulation runs at 500 Hz.

The dataset is generated using the same quadrotor model and simulation environment, with a Koopman-based model predictive controller (MPC) \cite{rajkumar2025real} serving as the expert controller. Each sample consists of the quadrotor state, the corresponding reference trajectory and the four individual motor thrusts generated by the expert.

Eight trajectory families are considered during dataset generation, including hovering, horizontal and vertical motion, circular, elliptical, rectangular, helical and sinusoidal trajectories. Each reference trajectory is initially represented by 11 waypoints uniformly distributed over a prediction horizon of 1 s, with a temporal spacing of 100 ms.

To improve the controller's ability to recover from deviations from the desired trajectory, the dataset is augmented by introducing random perturbations into the quadrotor's position, linear velocity, orientation and angular velocity. Following each perturbation, the expert controller is allowed to perform five consecutive recovery steps, corresponding to 100 ms of closed-loop operation. The resulting state, temporally aligned reference trajectory and corresponding expert motor thrusts are then recorded.

The resulting dataset comprises 220,000 samples collected from 440 simulated flights, of which 80\% are augmented samples and 20\% correspond to nominal flight conditions.

The dataset is partitioned at the flight level into 200,000 training samples (90.9\%) and 20,000 validation samples (9.1\%). The validation trajectories are generated independently using different random seeds while retaining the same trajectory families as the training dataset. This ensures that no flight is shared between the two subsets.
\subsection{Training Procedure}
Both neural controllers are trained through supervised imitation learning by minimizing the mean squared error between the predicted and expert-generated normalized motor thrusts. The input and output variables are standardized using statistics computed exclusively from the training dataset. 
To accommodate variable-length trajectory references, the number of reference waypoints is varied during training, with \(K\in\{2,3,11\}\), while maintaining a constant prediction horizon of 1 s. 
Both architectures are trained for 100 epochs using the Adam optimizer, with an initial learning rate of 0.002, a cosine annealing learning rate schedule and a batch size of 500. The model achieving the lowest mean validation root-mean-square error across the three training reference configurations is retained for closed-loop evaluation.
All training experiments are repeated using five independent random seeds to evaluate the sensitivity of the learned controllers to training initialization.

\section{Experimental setup}

Following training, the Transformer is deployed on the simulated Skydio X2 quadrotor to evaluate its closed-loop control performance. Three experiments are conducted, and a separate
cross-attention ablation, to investigate the controller's generalization capabilities, each addressing a specific research question.

\subsection{Generalization to unseen trajectories:} Can the Transformer generate individual motor thrust commands that enable the quadrotor to accurately track trajectories unseen during training?

This experiment evaluates the tracking capabilities of the proposed controller on both familiar and previously unseen trajectories. Its performance is compared with that of the expert MPC and the MLP baseline in terms of tracking accuracy and motor thrust smoothness.

\subsection{Reference-length generalization:} Can a Transformer trained on a discrete set of reference lengths maintain its tracking performance when supplied with a previously unseen number of reference waypoints?

To investigate this question, the Transformer is evaluated using reference sequences of lengths \(K\in\{5,7,9\}\), which were excluded from the training process. The prediction horizon is maintained at 1 s across all configurations, allowing the influence of reference length on closed-loop tracking performance to be investigated.

\subsection{Temporal generalization:} Can the Transformer maintain its tracking performance when the reference waypoints are distributed according to previously unseen, nonuniform temporal arrangements?

During training, the controller receives reference waypoints according to predefined temporal distributions. For instance, the complete reference sequence of length \(K=11\) consists of uniformly spaced waypoints with temporal offsets of:
\[
\boldsymbol{\tau}=[0,0.1,0.2,\ldots,0.9,1.0]\ \mathrm{s}.
\]
To evaluate temporal generalization, the controller is supplied with previously unseen temporal arrangements, such as:
\[
\boldsymbol{\tau}=[0,0.3,0.5,0.6,1.0]\ \mathrm{s}.
\]
Five distinct temporal arrangements are considered for each unseen reference length \(K\in\{5,7,9\}\), resulting in a total of 15 configurations evaluated across four unseen trajectories and five independent training seeds.

\subsection{ Cross-Attention Ablation Study}

To investigate the contribution of the attention mechanism to the observed tracking performance, a controlled ablation experiment is conducted by replacing the learned cross-attention weights of the Transformer decoder with uniform weights at inference time.

In the original Transformer, the scaled dot-product attention for each attention head is computed as
\[
\mathrm{Attention}(\mathbf Q,\mathbf K,\mathbf V)
=
\mathrm{softmax}
\left(
\frac{\mathbf Q\mathbf K^\top}{\sqrt{d_k}}
\right)\mathbf V,
\tag{A}
\]
where \(\mathbf Q\), \(\mathbf K\) and \(\mathbf V\) denote the query, key and value matrices, respectively, and \(d_k\) denotes the dimension of each key vector.

In the modified Transformer, all reference waypoints are assigned equal attention weights, yielding
\[
\mathrm{UniformAttention}(\mathbf V)
=
\frac{1}{K}\sum_{i=1}^{K}\mathbf v_i,
\tag{B}
\]
where \(K\) denotes the number of reference waypoints and \(\mathbf v_i\) is the corresponding projected value vector. All learned parameters and remaining network operations, including the encoder self-attention mechanism, are preserved.\\
The ablation study is conducted using the same 15 unseen temporal arrangements described in Section IV-C.

\subsection{ Performance Metrics}
The primary performance criterion adopted throughout the experiments is the three-dimensional root-mean-square error (RMSE) between the desired trajectory and the actual position of the quadrotor, defined as : 
\[
\mathrm{RMSE}_{p}
=
\sqrt{
\frac{1}{N}
\sum_{k=1}^{N}
\left\|
\mathbf{p}_{d,k}-\mathbf{p}_{k}
\right\|_2^2
},
\]
where \(\mathbf{p}_{d,k}\) and \(\mathbf{p}_{k}\) denote the desired and actual quadrotor positions at timestep \(k\), respectively, and \(N\) denotes the total number of control timesteps.\\

For the neural controllers, performance is reported as the mean and standard deviation across five independent training seeds. Tracking errors are evaluated over matched successfully completed flights. The flight is considered complete when the position error does not exceed a 6 m threshold.

\section{Results}

\begin{figure}[!htbp]
    \centering
    \includegraphics[width=1\columnwidth]{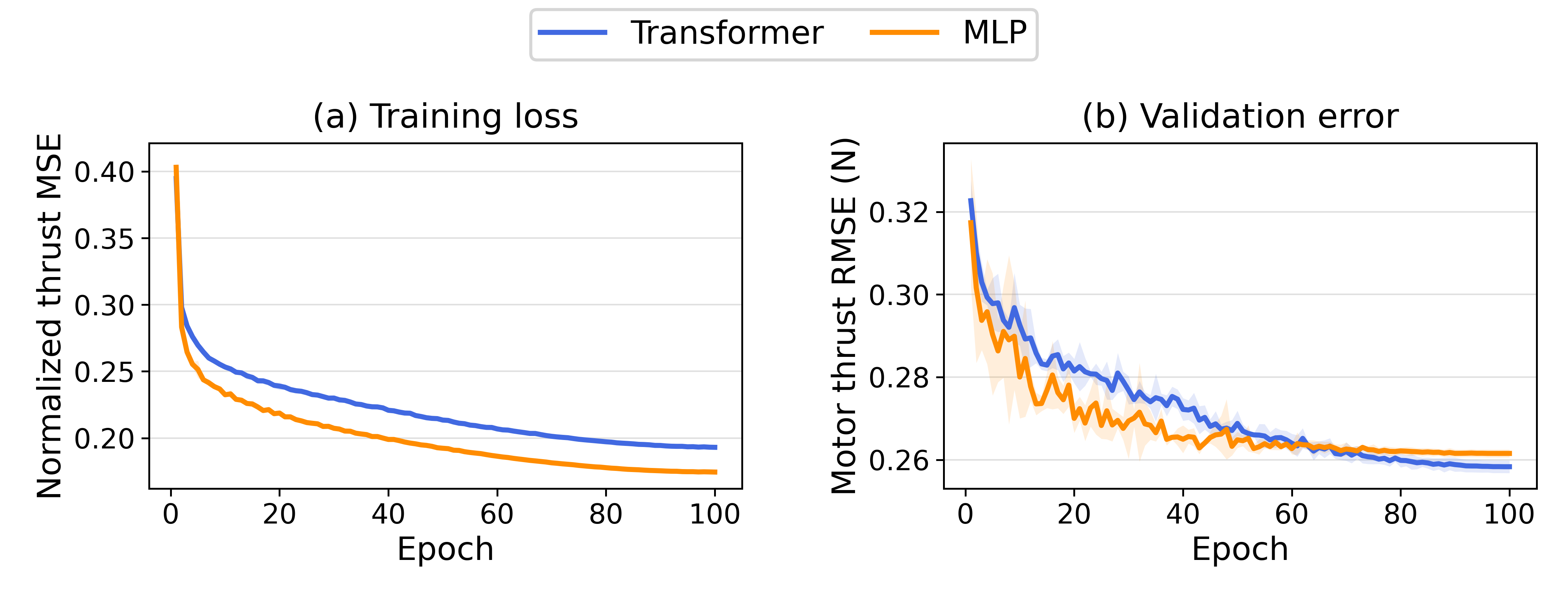}
    \caption{Supervised imitation of the MPC expert. Training loss and validation error for motor thrust prediction over 100 epochs, averaged across five training seeds.}
    \label{fig:r1}
\end{figure}

The supervised learning results of the Transformer and the MLP are presented in Fig. \ref{fig:r1}. The MLP achieves a lower training loss, while both architectures exhibit comparable validation errors at the end of training.

\begin{figure}[!htbp]
    \centering
    \includegraphics[width=1\columnwidth]{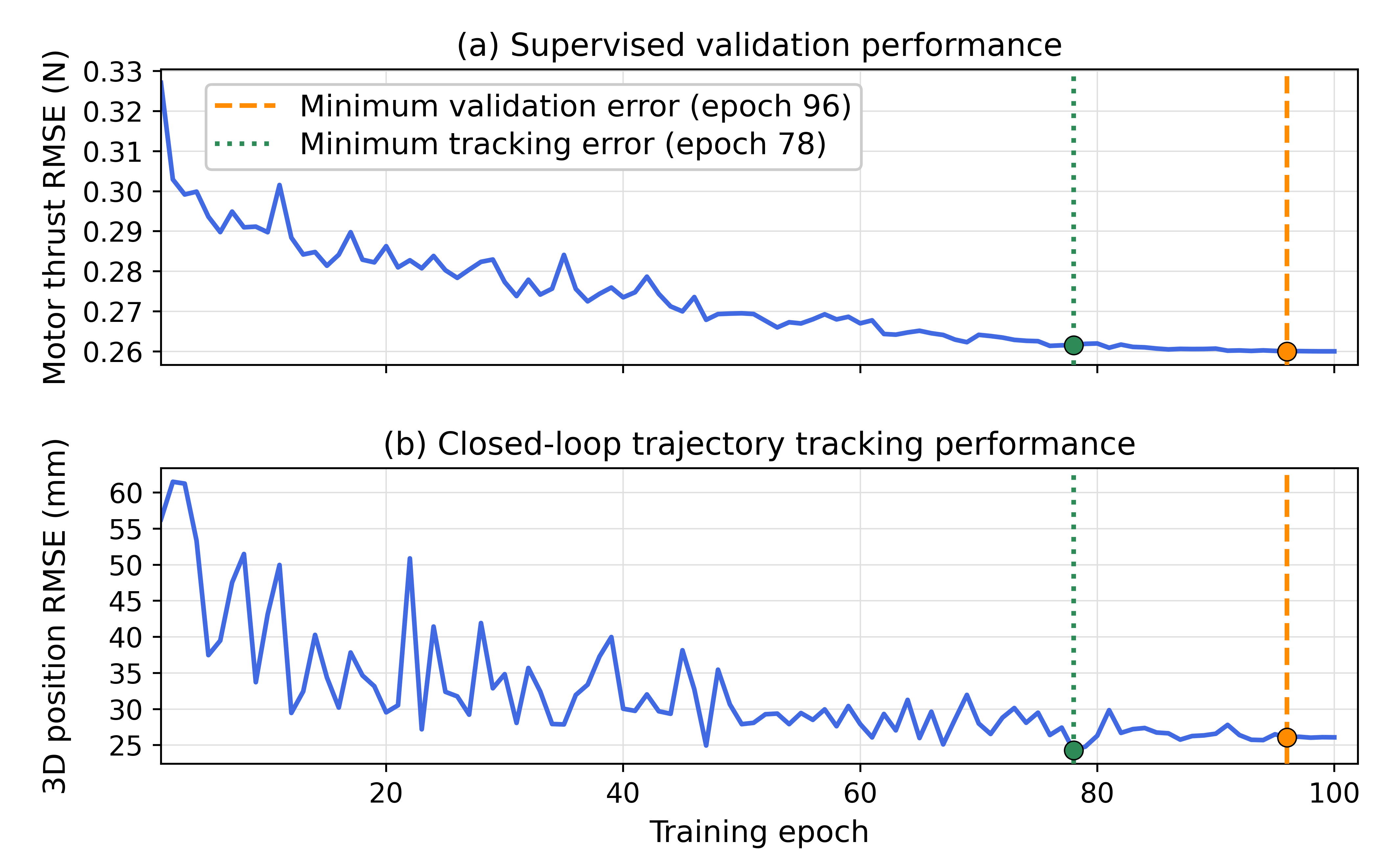}
    \caption{Evolution of Transformer performance throughout training. (a) Motor thrust RMSE on the validation dataset. (b) Mean closed-loop 3D position RMSE over four unseen trajectories. Minimum tracking and validation errors occur at epochs 78 and 96, respectively.}
    \label{fig:r2}
\end{figure}

Fig. \ref{fig:r2} illustrates the evolution of the supervised validation error and the closed-loop tracking error throughout training for a particular training seed. Although the lowest validation error is achieved at epoch 96, the lowest trajectory tracking error is obtained at epoch 78.

\subsection{Closed-Loop Tracking of Seen and Unseen Trajectories}
\begin{figure}[!htbp]
    \centering
    \includegraphics[width=1\columnwidth]{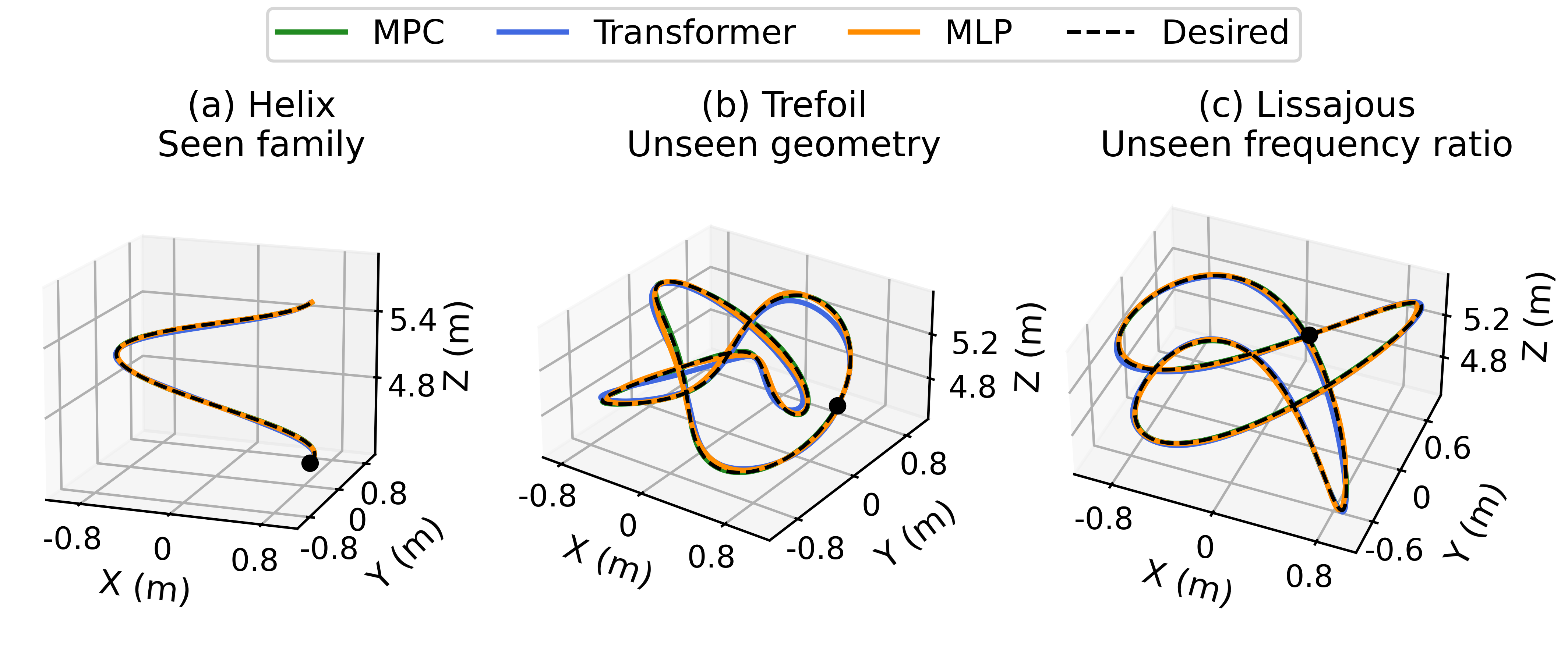}
    \caption{Closed-loop trajectory tracking using MPC, Transformer, and MLP controllers for (a) a helix belonging to a trajectory family encountered during training, (b) a trefoil with unseen geometry, and (c) a Lissajous curve with an unseen frequency ratio. Black dashed lines represent the desired trajectories.}
    \label{fig:r3}
\end{figure}

\begin{figure}[!htbp]
    \centering
    \includegraphics[width=1\columnwidth]{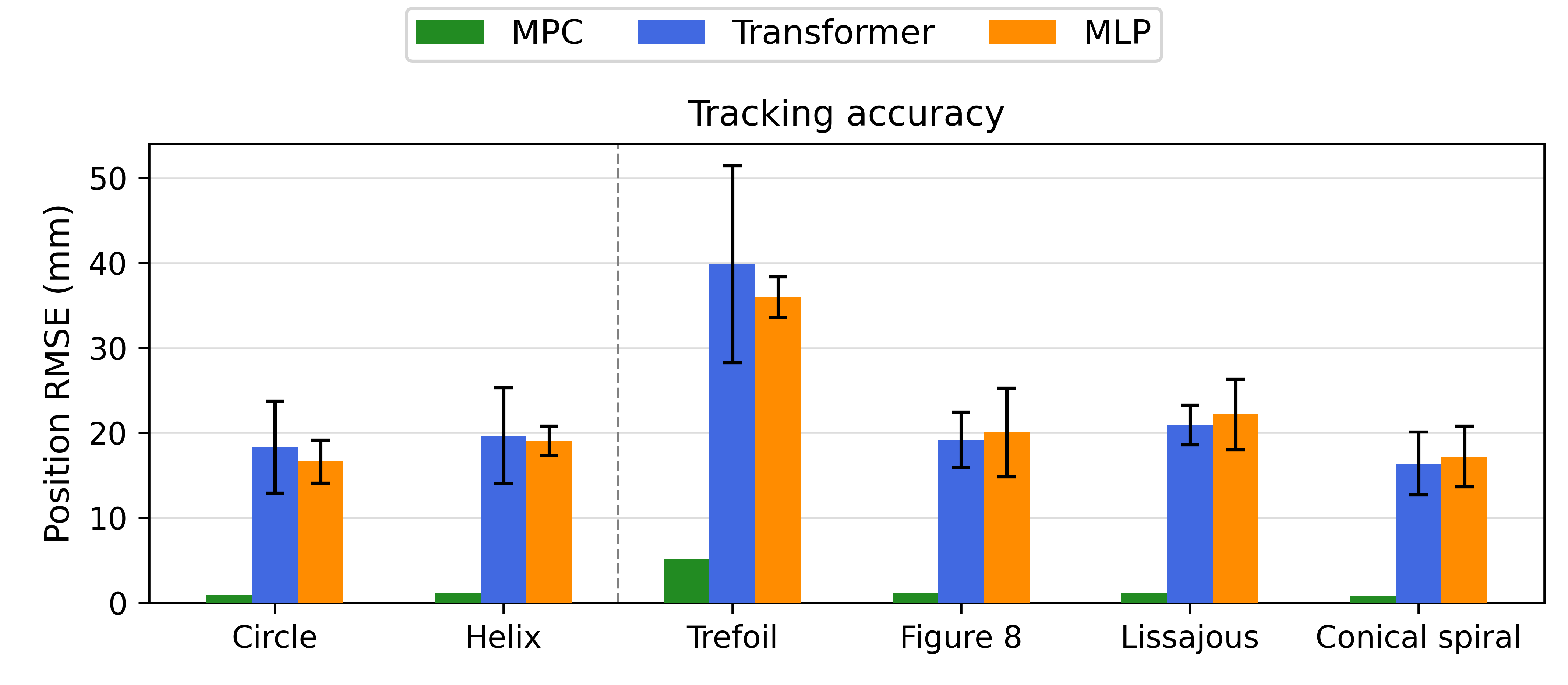}
    \caption{Tracking accuracy of the three controllers. The learned controllers use K = 11 waypoints. The dashed line separates trajectory families encountered during training from unseen test cases.}
    \label{fig:r4}
\end{figure}

Figs. \ref{fig:r3} and \ref{fig:r4} illustrate the trajectory tracking performance of the three controllers. Among the six evaluated trajectories, only the circular and helical trajectory families were included in the training dataset. Both the Transformer and the MLP successfully track all six trajectories with centimeter-level accuracy.

\begin{figure}[!htbp]
    \centering
    \includegraphics[width=1\columnwidth]{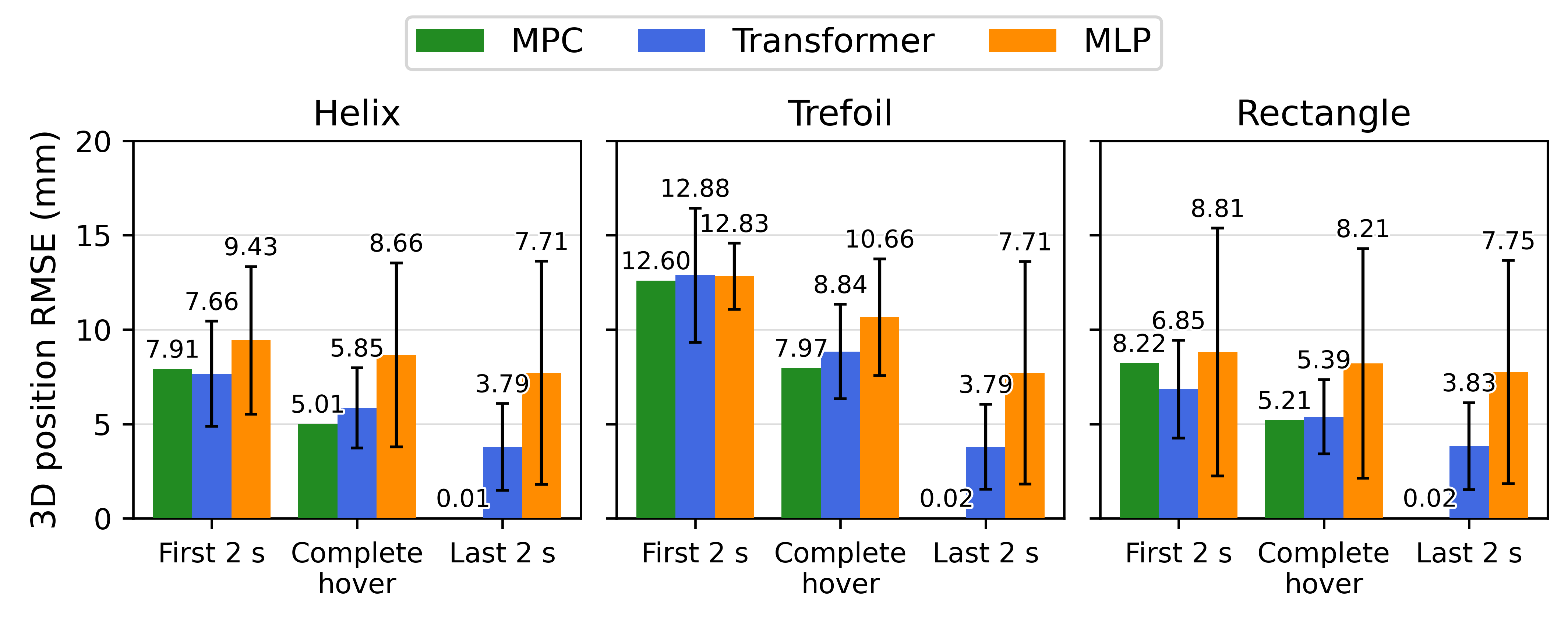}
    \caption{3D position RMSE during terminal hover following helix, trefoil, and rectangular maneuvers. Performance is evaluated over the first 2 s, the complete hover interval, and the final 2 s. Error bars indicate one standard deviation across five training seeds.}
    \label{fig:r5}
\end{figure}

The evaluation of tracking accuracy across different flight phases reveals that the Transformer achieves lower tracking errors than the MPC during certain transient phases. As shown in Fig. \ref{fig:r5}, during the first 2 s of hovering following the rectangular trajectory, the Transformer achieves a mean position RMSE of 6.85 mm, compared with 8.22 mm for the MPC and 8.81 mm for the MLP.

\begin{figure}[!htbp]
    \centering
    \includegraphics[width=1\columnwidth]{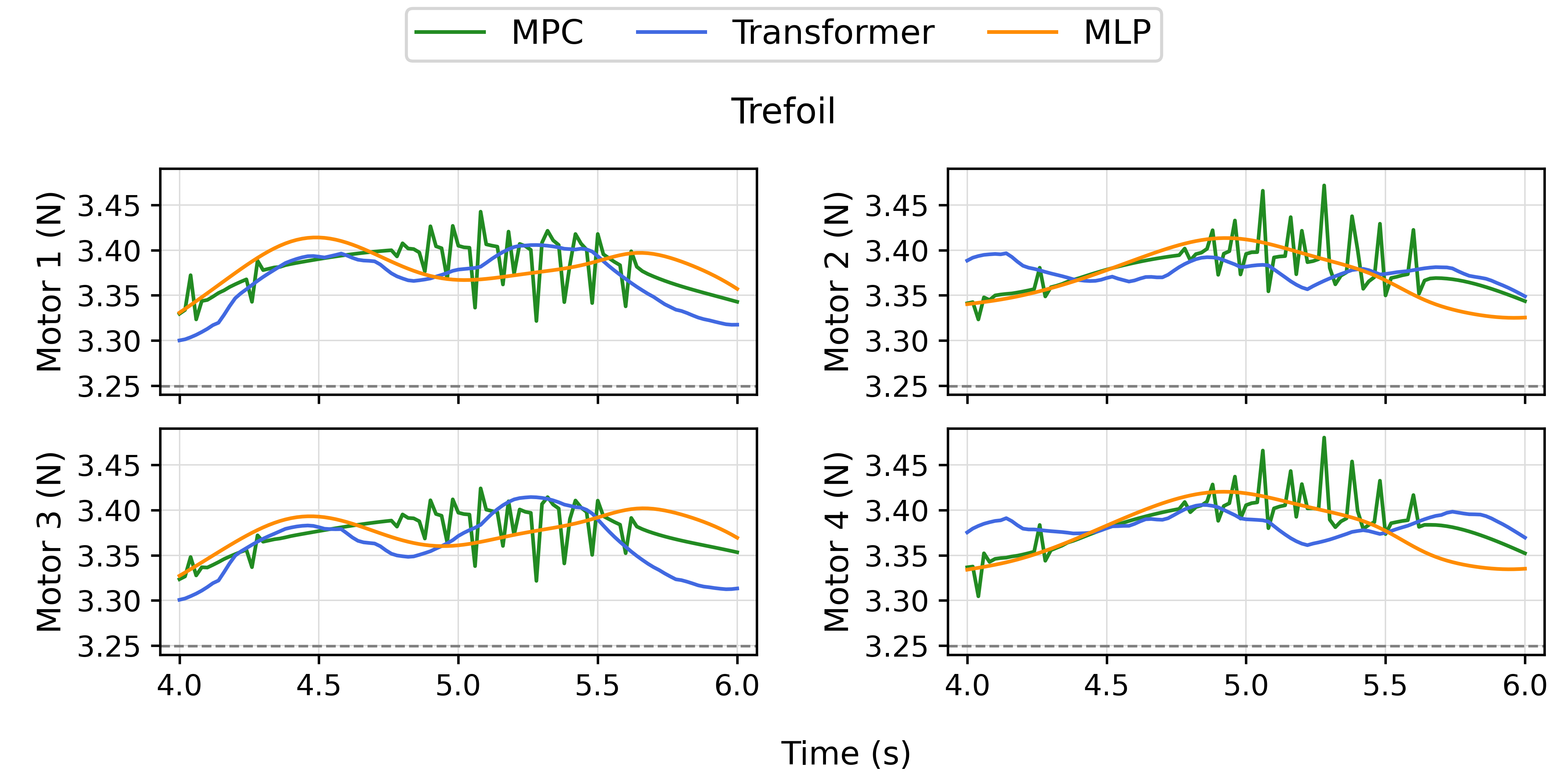}
    \caption{Individual rotor thrust commands generated by MPC, Transformer, and MLP controllers during a 2 s segment of trefoil trajectory tracking. Horizontal dashed lines indicate the nominal hover thrust per rotor ($mg/4 \approx  3.25 N$).}
    \label{fig:r6}
\end{figure}

Fig. \ref{fig:r6} presents the individual thrust commands generated by the three controllers for the four motors during trefoil knot tracking. During the illustrated segment of trefoil tracking, the MPC exhibits more pronounced thrust oscillations than both neural controllers.

\subsection{Reference-Length Generalization}
\begin{figure}[!htbp]
    \centering
    \includegraphics[width=1\columnwidth]{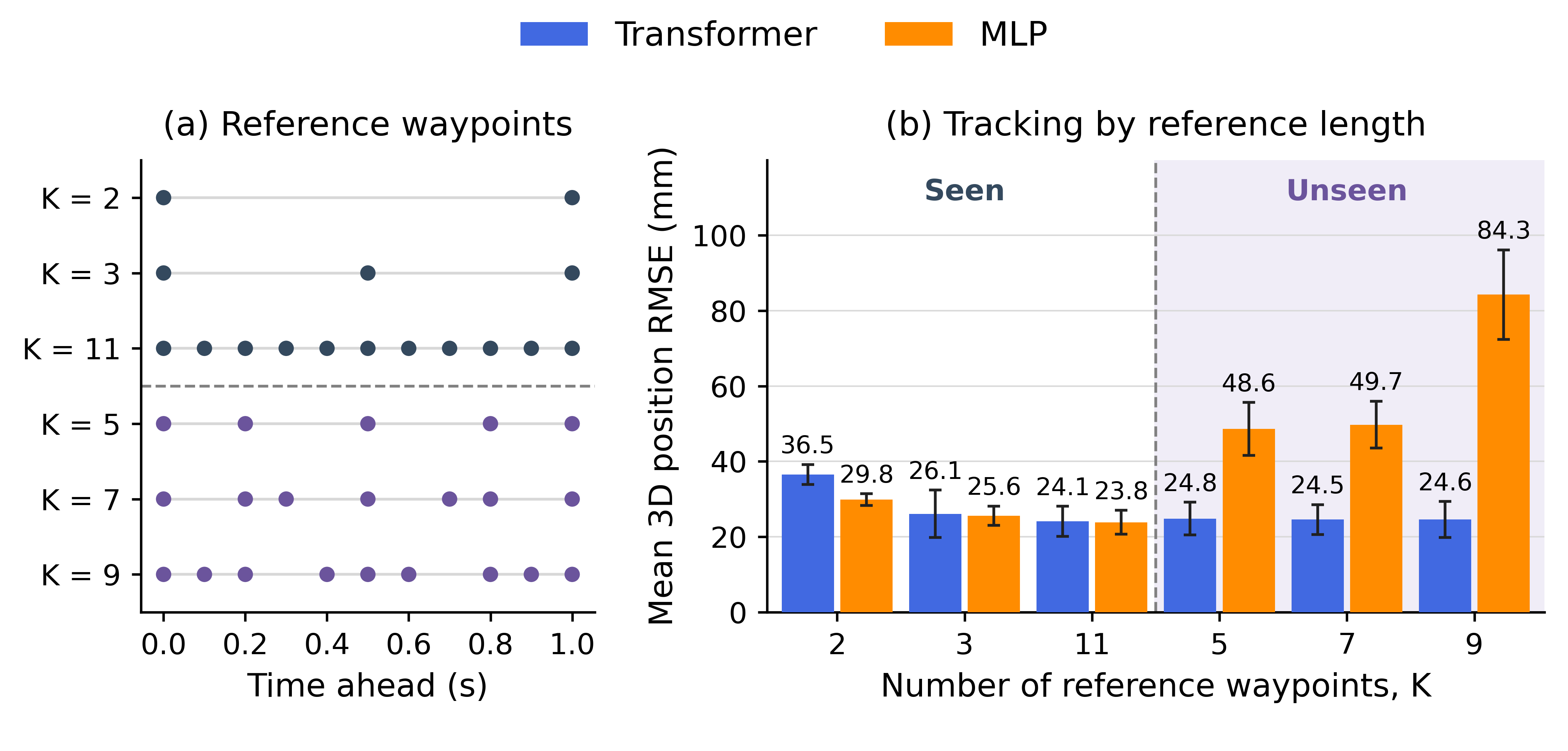}
    \caption{Generalization to unseen reference sequence lengths. (a) Temporal distribution of reference waypoints over the 1 s preview horizon for seen (K = 2, 3, 11) and unseen (K = 5, 7, 9) sequence lengths. (b) Mean 3D position RMSE over four unseen trajectories.}
    \label{fig:r7}
\end{figure}

Fig. \ref{fig:r7} illustrates the variation in tracking accuracy as a function of the number of reference waypoints. For reference lengths encountered during training, the MLP achieves a slightly lower mean tracking RMSE than the Transformer. When previously unseen reference lengths are introduced, the tracking RMSE of the Transformer remains relatively consistent, ranging from 24.54 to 24.81 mm, whereas that of the MLP ranges from 48.60 to 84.25 mm.

Across the three unseen reference lengths, the Transformer achieves a mean tracking RMSE of \(24.65\pm4.28\) mm, compared with \(60.86\pm6.30\) mm for the MLP, corresponding to a reduction of 59.5\%.

\subsection{Temporal Generalization}
\begin{figure}[!htbp]
    \centering
    \includegraphics[width=0.8\columnwidth]{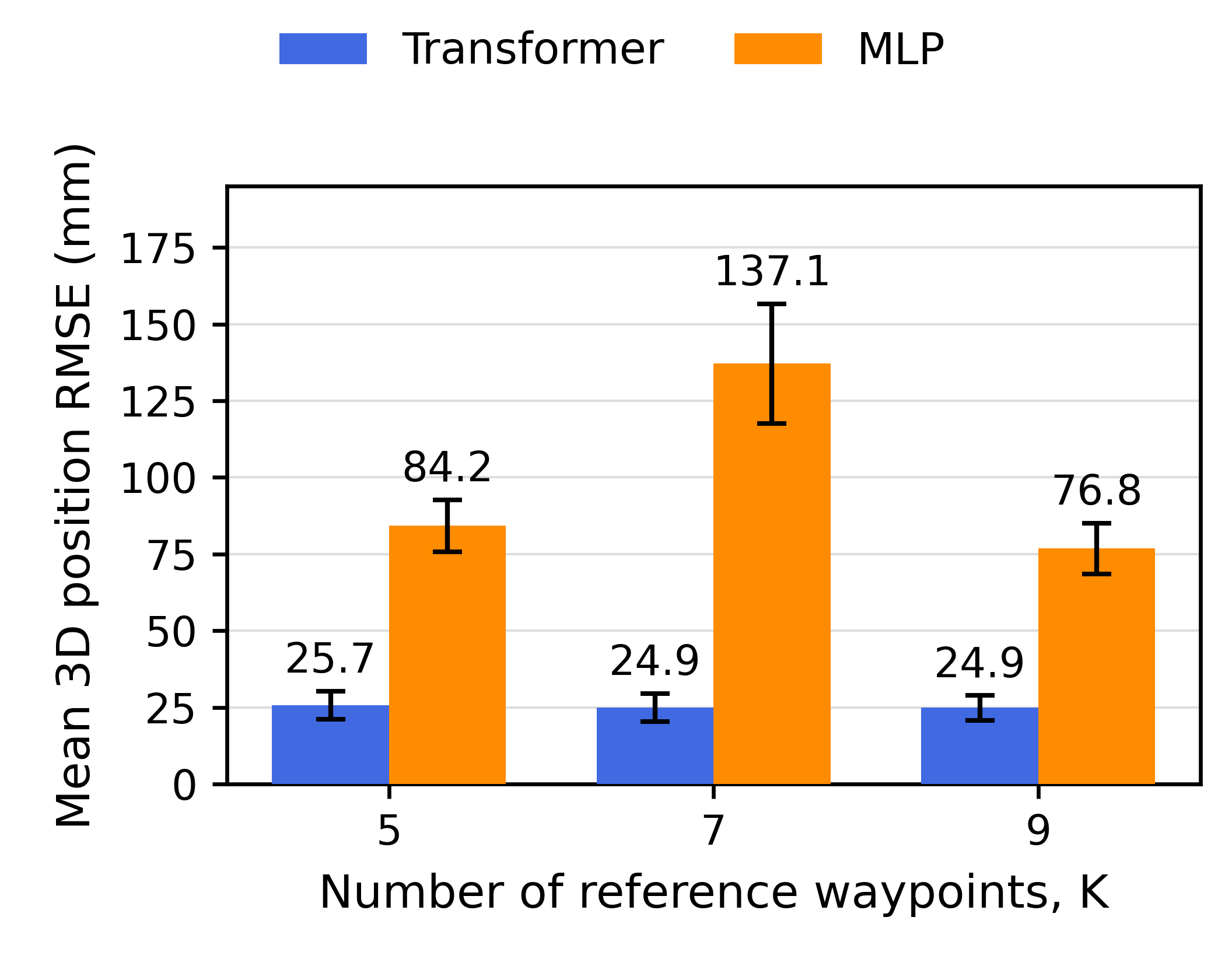}
    \caption{Tracking performance under unseen temporal distributions of reference waypoints. For each sequence length, five nonuniform waypoint arrangements are evaluated over four trajectories. Only flights completed by both controllers are included. At K = 7, eight MLP failures reduced the comparison to 92 of 100 matched pairs.}
    \label{fig:r8}
\end{figure}

The tracking performance of the MLP further deteriorates when the temporal distribution of the reference waypoints is varied, as illustrated in Fig. \ref{fig:r8}.

Across the 15 unseen temporal arrangements, the Transformer achieves a mean tracking RMSE of \(25.15\pm4.35\) mm, compared with \(99.40\pm10.72\) mm for the MLP over matched successfully completed flights, corresponding to a reduction of 74.70\%.

The Transformer successfully completes all 300 simulations, while the MLP completes 292.

 \subsection{Cross-Attention Ablation Study}
 
\begin{figure}[!htbp]
    \centering
    \includegraphics[width=0.8\columnwidth]{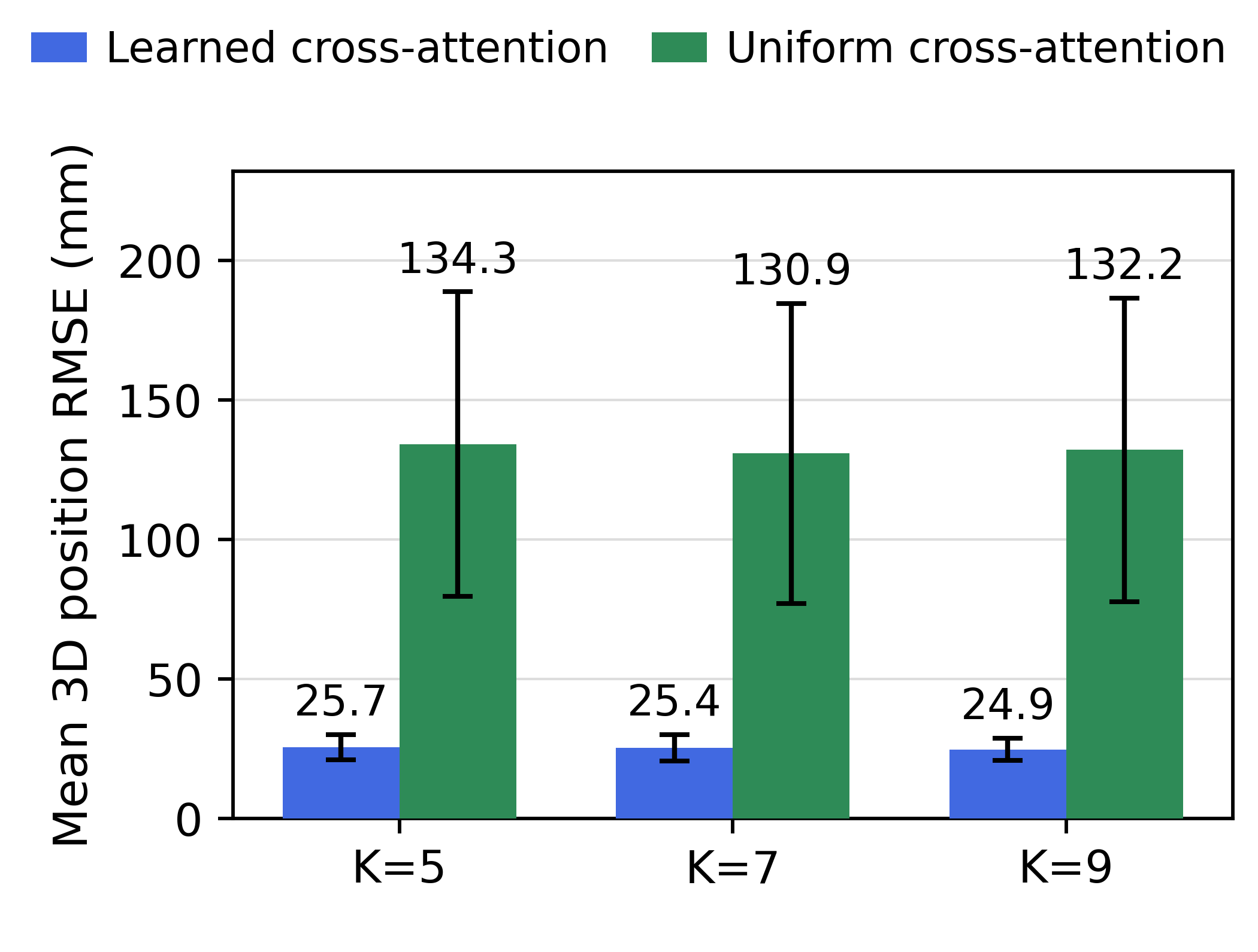}
    \caption{Effect of learned cross-attention on tracking performance under unseen reference sequence lengths and temporal distributions. Replacing learned cross-attention weights with uniform weights increases the mean 3D position RMSE more than fivefold for all evaluated sequence lengths.}
    \label{fig:r9}
\end{figure}

Fig. \ref{fig:r9} presents the results of the cross-attention ablation experiment, comparing the original Transformer employing learned cross-attention (Eq. A) with its modified counterpart employing uniform cross-attention (Eq. B).

For unseen reference configurations, replacing learned cross-attention with uniform weighting increases the mean tracking RMSE from \(25.33\pm4.43\) mm to \(132.46\pm54.26\) mm, corresponding to a 5.23-fold increase. Both configurations successfully complete all 300 flights without motor thrust saturation.

\section{Discussion}
The results indicate that even a lightweight Transformer can perform several fundamental functions of a UAV autopilot in simulation, including stabilization, low-level control and trajectory tracking.

The evaluation of the controller throughout training reveals that the model achieving the lowest supervised validation error does not necessarily achieve the best closed-loop trajectory tracking performance. This observation motivates the direct evaluation of learned flight controllers within the feedback loop. It is particularly relevant to the development of unified VLA architectures, whose performance should also be evaluated according to the resulting physical behavior of the controlled system.

The trajectory tracking experiments provide evidence that a Transformer can directly generate individual quadrotor motor thrusts and generalize to previously unseen geometric trajectories with centimeter-level accuracy. The Transformer also exhibits competitive transient regulation performance compared with the KQ-LMPC expert during the transition from trajectory tracking to hovering. Furthermore, the reduced oscillations in individual motor thrust commands may offer advantages in terms of energy consumption and actuator wear, although these aspects require further investigation.

Throughout these experiments, the MLP exhibits comparable performance and occasionally outperforms the Transformer during certain flight maneuvers. However, a substantial difference between the two architectures emerges when varying the number and temporal distribution of reference waypoints.

The Transformer generalizes considerably better than the conventional MLP to reference lengths never encountered during training, without requiring additional training or reference interpolation. This capability is particularly relevant to the development of unified VLA architectures, where trajectory references may be sparse and their lengths may vary according to the complexity of the navigation task.

The temporal generalization experiment further demonstrates the ability of the Transformer to maintain accurate trajectory tracking under previously unseen temporal distributions of reference waypoints. Such flexibility is desirable for a unified architecture in which high-level navigation instructions may generate trajectory references with different levels of temporal resolution. Extending this capability to asynchronously updated, language-conditioned references constitutes a promising direction for future research.

Finally, the cross-attention ablation study highlights the importance of learned reference weighting in the proposed controller. The comparable degradation in tracking accuracy observed under unseen reference configurations suggests that adaptive cross-attention contributes to the overall trajectory tracking capability of the trained Transformer.

\section{Conclusion}
In this letter, we have investigated the potential of lightweight Transformers to narrow the performance gap between conventional and neural network-based flight controllers. The results demonstrate that a Transformer trained through imitation learning can directly generate individual quadrotor motor thrusts and track previously unseen trajectories with centimeter-level accuracy in closed-loop simulations.

Although the Transformer and the conventional MLP exhibit comparable tracking performance on unseen geometric trajectories, the Transformer demonstrates superior generalization capabilities when confronted with previously unseen reference lengths and temporal arrangements, without requiring retraining or reference interpolation.

The long-term objective of this work is to progressively extend the flight controller itself into a unified Vision-Language-Action architecture, allowing visual perception, instruction understanding and physical control to be integrated within a single learned policy.

Future work will investigate whether cascaded Transformer architectures trained on larger and more diverse datasets can further improve closed-loop tracking accuracy. Particular attention will also be devoted to progressively reducing the amount of trajectory information supplied to the controller and extending the capabilities of the same network to motion planning, obstacle avoidance and high-level language-conditioned flight control.


\bibliographystyle{ieeetr}
\bibliography{references}

\end{document}